\documentclass[10pt,twocolumn,letterpaper]{article}

\usepackage[applications]{wacv}

\usepackage{amsmath,amssymb,mathtools}
\usepackage{graphicx}
\usepackage{booktabs}
\usepackage{multirow}
\usepackage{tabularx}
\usepackage{array}
\usepackage{enumitem}
\usepackage{xspace}
\usepackage{pifont}
\usepackage{adjustbox}
\usepackage{subcaption}
\usepackage{makecell}
\usepackage{microtype}
\newcommand{\method}{WorldBind\xspace}
\newcommand{\ramp}{RAMP\xspace}

\newcommand{\ndtw}{N-DTW\xspace}

\definecolor{wacvblue}{rgb}{0.21,0.49,0.74}
\usepackage[pagebackref,breaklinks,colorlinks,allcolors=wacvblue]{hyperref}

\def\wacvPaperID{223}
\def\confName{WACV}
\def\confYear{2027}

\title{WorldBind: Binding Intent and Consequence for Vision-Language-Action Policies}

\author{\textbf{Lurui Wang}$^{1,2}$\qquad \textbf{Yongkang Cheng}$^{3}$\qquad \textbf{Can Xu}$^{1\dagger}$\\
{\normalsize $^{1}$College of Smart Agriculture (College of Artificial Intelligence), Nanjing Agricultural University}\\
{\normalsize $^{2}$Johns Hopkins University\qquad $^{3}$Mohamed bin Zayed University of Artificial Intelligence}\\
{\tt\small lwang255@jh.edu, 2571642004@qq.com, xucan@njau.edu.cn}
}

\begin{document}
\maketitle
\begin{NoHyper}\let\thefootnote\relax\footnotetext{$^\dagger$Corresponding author.}\end{NoHyper}
\begin{abstract}
Robots increasingly understand what to do, yet they often fail to realize what their actions should physically change. Existing Vision-Language-Action (VLA) models extract strong semantic intent from visual observations and language instructions, enabling goal recognition, instruction following, and task-level planning. However, directly translating intent into actions can compress local geometry, contact evolution, and long-horizon execution details into a single control output. We present \method, a VLA control framework that binds intent and consequence inside the action generation process. \method follows a simple principle: \textbf{Action = Intent + Consequence}. A VLM planner produces semantic plan tokens, while a coupled generator forms action tokens together with latent world-transition tokens supervised by real future observations. Thus, the policy does not render an explicit future image or goal and then chase it; instead, action generation is trained with a consequence branch that predicts the latent transition the action should realize, without exposing future targets to the Action stream. We further introduce \ramp, a reliability-aware motion prior that initializes generation from a filtered mixture of action-state memory and Gaussian noise, preserving motion continuity while retaining freedom to correct stale history. Experiments validate these design choices: \method achieves competitive performance on the LIBERO benchmark with a compact VLA backbone and is successfully deployed on UR5e real-robot drawing tasks. The results show that consequence-aware action generation improves not only task execution, but also the physical traces left by the robot.
\end{abstract}

\section{Introduction}
Robot action is not only body motion; it also leaves a trace in the world. When a robot draws a curve, the hand trajectory and the ink trace are formed together. When it opens a door, arm motion and door rotation are coupled. When it grasps an object, the target, contact point, finger closure, and subsequent object motion jointly determine success. A meaningful action is therefore not merely a response to an instruction, but a commitment to a future physical state. The key challenge for general robot policies is not only to understand the task, but to turn that understanding into execution that produces the intended physical consequence.

\begin{figure*}[t]
  \centering
  \includegraphics[width=0.98\textwidth]{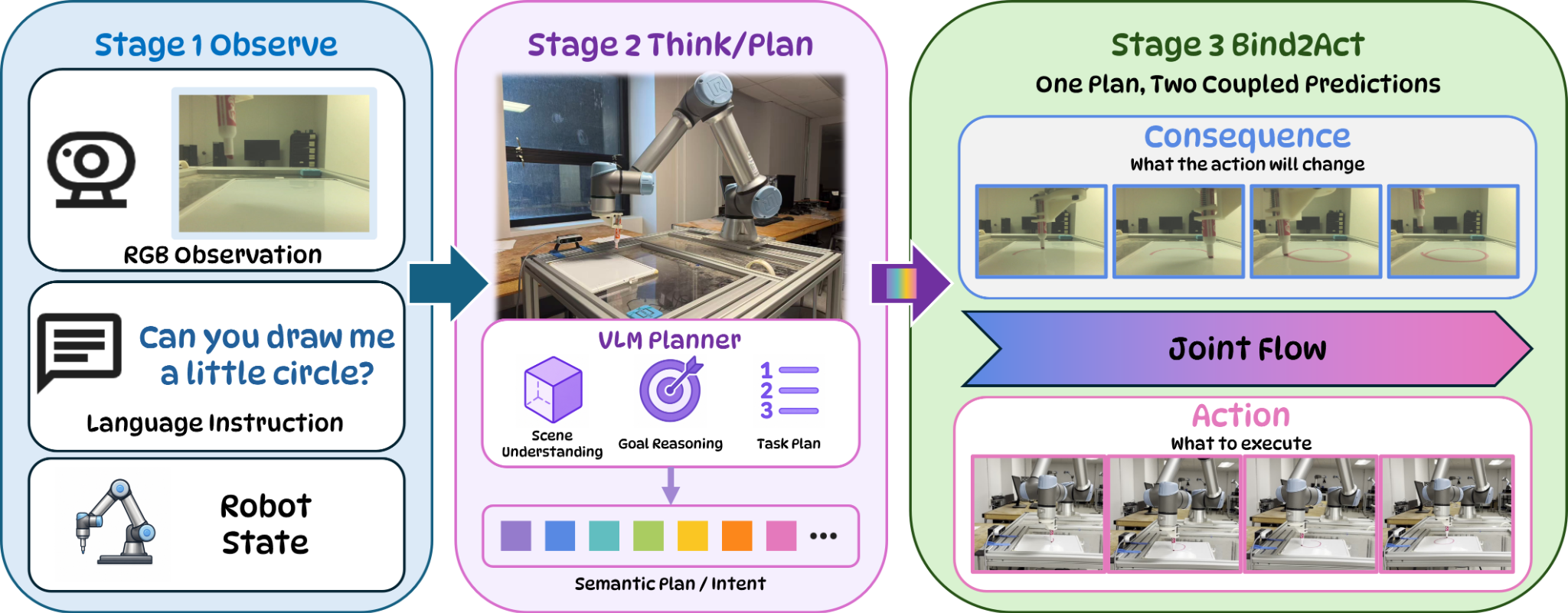}
  \caption{\textbf{WorldBind overview.} The robot observes the scene, uses a VLM planner to form a semantic plan, and then enters a coupled Bind2Act stage. Instead of treating future change as an external target, \method jointly predicts \emph{consequence} (what the action will change) and \emph{action} (what the robot should execute) under the same semantic plan.}
  \label{fig:overall}
\end{figure*}

Vision-Language-Action models (VLAs) have made substantial progress toward this goal by leveraging pretrained multimodal representations. They map visual observations, language instructions, and robot states into executable actions, inheriting broad semantic priors for object grounding, relation understanding, and task planning \cite{rt2,openvla,pi0,pi05,gr00t,smolvla}. Recent work further improves continuous action modeling, action chunking, efficient fine-tuning, flow or diffusion action decoding, compact architectures, and deployment efficiency \cite{openvlaoft,flower,simvla,vlacache,quantvla,a1}. These advances show that VLMs can provide strong task-level semantics for robotic control.

However, task-level semantics do not automatically determine physical execution. Language and vision usually describe goals, relations, and events, whereas a robot must output continuous, local, contact-sensitive control sequences. The mismatch becomes pronounced in tasks sensitive to local geometry, contact timing, curvature, and long-range structure: a robot may understand ``draw a circle'' without preserving curvature, understand ``write a character'' without maintaining stroke structure, or understand ``grasp the target'' without closing at the correct contact point. Recent reasoning and spatially grounded VLAs introduce intermediate plans, chain-of-thought, affordance cues, action maps, or geometric representations to bridge part of this gap \cite{acotvla,deepthinkvla,gta,molmoact2,affordancevla,actionmap,rocket,consisvla4d,mantis}. Yet the physical consequence of the generated action often remains only implicit.

To make this missing physical signal available to a VLA policy, recent methods have introduced future feedback into robot control. Some approaches generate future images, videos, goal observations, or subgoals as intermediate plans before action prediction \cite{unipi,robodreamer,dreamvla,cosmospolicy}. Others learn latent predictive representations or world-action models, using future states as training-time supervision or action-conditioned dynamics feedback \cite{vlajepa,fastwam,gaussiandream,causalwm}. More recent systems attempt to unify language reasoning, future prediction, and action synthesis within a shared model or decision chain \cite{worldvla,rynnvla,dit4dit,memoryvlapp,mmadavla}. These directions reveal a useful principle: a robot action should be treated as a physical intervention that changes the world.

Nevertheless, an interface problem remains: how should high-level semantics condition low-level physical consequences? Existing methods demonstrate that future information can help as a blueprint, representation, auxiliary loss, or prior. But for execution, the useful future is not arbitrary visual change; it is the transition relevant to the current intent. Which contact should happen? Which local curve should be preserved? Which state transition makes a long-horizon plan reliable? The central question is therefore how to make future-transition supervision shape action generation without turning future labels into action inputs.

We propose \method, a robot control framework for this semantic-to-physical crafting problem. Its core principle is \textbf{Action = Intent + Consequence}.
The equation is not a literal vector addition. It defines a division of roles: the VLM provides task intent, a consequence-grounded generator predicts an action-relevant world transition, and the action head is optimized together with that transition predictor. As illustrated in Fig.~\ref{fig:overall}, \method does not explicitly render a future image, video, or goal observation and then chase it. Instead, latent future-transition supervision is folded into the same masked generator that produces the action chunk.

\method realizes this principle through VLM-guided consequence crafting. A VLM planner provides semantic tokens that carry the task context from the current observation and instruction. A lower-level BindFlow generator then updates Action and Consequence streams under a structured causal mask. The Consequence stream is supervised by relative latent encodings of real future observations; it is therefore a training signal for action-relevant world transition, rather than an explicit image target or a label fed to the Action stream. This places the semantic strength of VLAs and the physical signal of future-state supervision into a single action interface.

The source distribution of action generation is equally important. Diffusion and flow policies were originally motivated by high-fidelity generative modeling, where generation commonly begins from uninformed Gaussian noise because no meaningful prior state is available \cite{ddpm,ddim,flowmatching,rectifiedflow}. Robot control operates in a different regime. Modern robots continuously sense proprioception, visual state, and recent execution history; starting every prediction from random noise wastes transport distance under a limited sampling budget. History-informed initialization offers a shorter path to future actions, as explored by action-to-action flow matching \cite{a2a}. However, previous actions are not always trustworthy: a real robot may already have drifted, missed contact, or followed an outdated local plan. \method therefore introduces \ramp{} (Reliability-Aware Motion Prior), an observation-conditioned source that keeps the reliable part of motion memory and injects noise only where correction freedom is needed.

Extensive experiments validate the effectiveness of this design. \method achieves competitive performance on LIBERO with a compact 0.5B VLM planner and is successfully deployed on UR5e real-robot tasks. Ablations verify the roles of consequence grounding, coupled plan-consequence-action interaction, and \ramp-based action initialization. In short, \method reframes VLA control from instruction following alone to action generation with physical expectation. Our contributions are:
\begin{itemize}[leftmargin=1.2em]
  \item We formulate robot action generation as a semantic-to-physical crafting problem and introduce BindFlow, a coupled plan-consequence-action generator following the principle \textbf{Action = Intent + Consequence}.
  \item We propose \ramp, a reliability-aware motion prior that filters action-state memory with Gaussian noise for efficient and robust few-step generation.
  \item We evaluate \method on both LIBERO and UR5e drawing tasks, measuring not only plan-level success but also the physical traces, trajectory errors, and drift left by robot actions.
\end{itemize}

\section{Related Work}
\subsection{Vision-Language-Action Policies with Future Feedback}
Vision-Language-Action models use pretrained vision-language representations to map visual observations, language instructions, and robot states into executable actions \cite{rt2,openvla,pi0,pi05,gr00t,smolvla}. Recent variants improve continuous action heads, action chunking, efficient fine-tuning, token caching, quantization, compact backbones, and flow-based deployment \cite{openvlaoft,flower,simvla,starvla,vlanext,vlacache,quantvla,a1,vote,seewhatmatters}. These methods demonstrate strong task-level semantic understanding, but the physical consequence of an action is usually not modeled as a first-class variable. Another line of work inserts intermediate reasoning or spatial feedback between language and action, including chain-of-thought, interactive correction, affordance grounding, action maps, and 3D/4D geometric representations \cite{acotvla,deepthinkvla,gta,molmoact2,affordancevla,actionmap,rocket,consisvla4d,mantis,actionmanifold}. Such representations make the decision process more structured, yet they often specify where or what to act on rather than what world transition the action should realize.

Future-aware VLAs address the same gap from the dynamics side. One family first predicts future images, videos, goal observations, or subgoals, then converts them into actions through a policy or inverse dynamics module \cite{unipi,robodreamer,dreamvla,cosmospolicy}. Another family jointly models future, language, and action through latent transition alignment, video-action modeling, world-action priors, or memory-imagination mechanisms \cite{vlajepa,fastwam,gaussiandream,worldvla,rynnvla,causalwm,dit4dit,memoryvlapp,mmadavla,chainofworld,lawam,beingh07}. These methods show that future feedback improves physical dynamics understanding. However, the future is often used as an external blueprint, auxiliary supervision, or parallel output. \method differs by coupling the action generator with a consequence-supervised transition branch under the VLM intent, so future supervision shapes the learned action field without being exposed as a future label to the Action stream.

\subsection{Generative Action Decoding from Gaussian Priors}
Generative action decoders are widely used to model multimodal robot behavior. Compared with direct regression, latent action chunks, energy-based policies, diffusion policies, and flow-based decoders can represent multiple feasible actions and reduce mode averaging in contact-rich tasks \cite{act,ibc,diffusionpolicy,flowmatching,rectifiedflow}. This expressiveness comes with a sampling cost. Classic diffusion sampling relies on an iterative denoising chain; accelerated samplers, ODE solvers, progressive distillation, and consistency-style models reduce the number of required steps \cite{ddpm,ddim,dpmsolver,progressivedistill,consistencymodels}. Flow matching and rectified flows further simplify the transport path from a source distribution to data. In robotics and VLAs, these decoders remain powerful, but a pure Gaussian source is inefficient for closed-loop control because the robot already has structured observations, proprioception, and recent actions.

Recent policies therefore question whether actions must always be generated from random noise. Action-to-action flow matching initializes generation from previous proprioceptive action sequences rather than uninformed noise, showing that temporal continuity can shorten the transport path for policy generation \cite{a2a}. This observation motivates history-aware motion priors, but history-only priors may propagate stale local plans, accumulated drift, or failed contacts. \method builds on this insight with \ramp, an observation-conditioned prior that filters motion memory with Gaussian noise. It retains the short path of history-informed priors while preserving the ability to correct unreliable history.

\section{Method}

\subsection{Overview}

\begin{figure*}[t]
    \centering
    \includegraphics[width=0.98\textwidth]{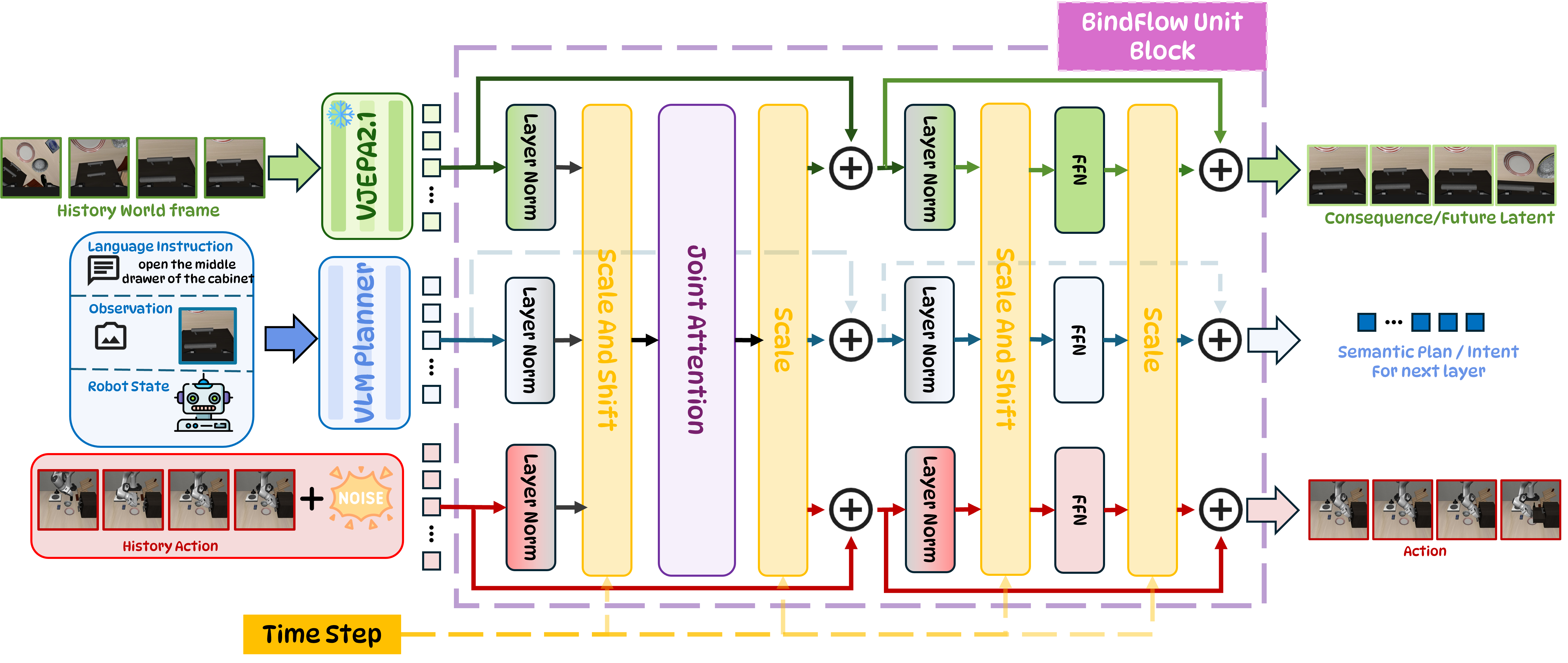}
    \caption{\textbf{Major pipeline of \method.}
    History world frames are encoded into world latent tokens, the
    current observation, instruction, and robot state are converted into
    Semantic Plan tokens by the VLM planner, and previous actions with
    noise initialize the Action stream through \ramp. BindFlow updates
    Consequence, Semantic Plan, and Action streams through masked joint
    attention and stream-specific experts.}
    \label{fig:pipeline}
\end{figure*}

\method turns VLA semantics into physically grounded execution through
the principle: \textbf{Action = Intent + Consequence}. As shown in
Fig.~\ref{fig:pipeline}, this principle is implemented by three aligned
streams: Semantic Plan, Consequence, and Action. The Semantic Plan stream
carries task intent from the VLM planner, the Consequence stream predicts
future world latents, and the Action stream produces executable controls.
Future observations supervise the Consequence stream; through shared
BindFlow parameters and the joint objective, this supervision encourages
Action to explain the world change it causes, rather than merely imitate
demonstrated controls.

Given an RGB observation $O_t$, language instruction $\ell$, robot state
$q_t$, history world frames $X_{<t}$, and previous actions $A_{<t}$,
\method predicts an action chunk $A_{t:t+H-1}$. The VLM planner extracts
raw final-layer tokens as the Semantic Plan,
\begin{equation}
    S = E_{\mathrm{vlm}}(O_t,\ell,q_t).
\end{equation}
History world frames are encoded by a frozen world encoder,
\begin{equation}
    Z^{\mathrm{obs}} = P_w(E_w(X_{<t})),
\end{equation}
where $E_w$ is V-JEPA2.1 ViT-B/16 and $P_w$ projects its tokens to the
BindFlow hidden dimension. The Action stream is initialized by \ramp,
\begin{equation}
    A_0=A_{\mathrm{src}}.
\end{equation}
BindFlow then updates the three streams
\begin{equation}
    [\text{Consequence}\mid \text{Semantic Plan}\mid \text{Action}],
\end{equation}
where the top stream outputs world / Consequence latents, the middle
stream carries Semantic Plan / Intent tokens, and the bottom stream
outputs the generated Action chunk.

\subsection{Consequence/Future Stream}

The Consequence stream provides the physical grounding signal for Action:
given history world states and an action hypothesis, the model should
predict the future world states caused by the action. We supervise this
prediction in the frozen V-JEPA2.1 latent space, where the projected
world latent of observation $O_k$ is
\begin{equation}
    z_k=P_w(E_w(O_k)).
\end{equation}
At time $t$, the source of the Consequence flow is the history latent
sequence
\begin{equation}
    Z_{\mathrm{src}}=[z_{t-H+1},\ldots,z_t],
\end{equation}
and the future target is
\begin{equation}
    Z^\star=[z_{t+1},\ldots,z_{t+H}].
\end{equation}
Semantic and Action conditions are provided inside BindFlow through
masked joint attention. Thus, the Consequence stream learns to transport
history world latents toward future world latents under the aligned
Action context. A valid action should therefore not only match the
demonstration, but also explain how the observed world evolves into the
future states it is supposed to cause.

\subsection{RAMP-Flow}

Gaussian initialization provides freedom but creates a long transport
path to structured robot actions. Previous actions provide a closer
source because robot motion is temporally continuous, yet pure history
can carry drift, failed contact, or stale plans. Following the motivation
of history-to-action transport~\cite{a2a}, \ramp constructs the Action
source:
\begin{equation}
    \bar A_{\mathrm{mem}} = F_{\psi}(A_{<t},S),
    \qquad
    \rho_{\psi}=R_{\psi}(A_{<t},S),
\end{equation}
\begin{equation}
    A_{\mathrm{src}}
    =
    \rho_{\psi}\odot\bar A_{\mathrm{mem}}
    +
    (1-\rho_{\psi})\odot\epsilon,
    \qquad
    \epsilon\sim\mathcal N(0,I).
    \label{eq:ramp}
\end{equation}
Here $\rho_{\psi}\in[0,1]^{H\times D}$, and $A_{\mathrm{src}}$ is the
initial state of the Action flow, not an additional stream. High reliability preserves motion memory, while low
reliability releases stochastic freedom for correction.

\subsection{BindFlow Unit}

Each BindFlow unit receives three streams at flow time $\tau$:
\begin{equation}
    U_\tau^{(l)}
    =
    [Z_\tau^{(l)} \mid S^{(l)} \mid A_\tau^{(l)}],
\end{equation}
where $Z_\tau^{(l)}$, $S^{(l)}$, and $A_\tau^{(l)}$ denote Consequence,
Semantic Plan, and Action tokens at layer $l$, respectively. The ordering
follows Fig.~\ref{fig:pipeline} from top to bottom.

A BindFlow unit has two residual sublayers. First, the three streams are
normalized, modulated by the flow timestep through scale-and-shift,
concatenated, and passed through masked joint attention. The outputs are
split back and added through residual connections. Second, each stream is
processed by its own normalization, scale-and-shift modulation, and
stream-specific FFN. Joint attention exchanges information across
streams, while the FFNs preserve stream-specific computation.

\subsection{Three-Stream Mask}
\label{sec:mask}

\begin{figure}[t]
    \centering
    \includegraphics[width=0.98\linewidth]{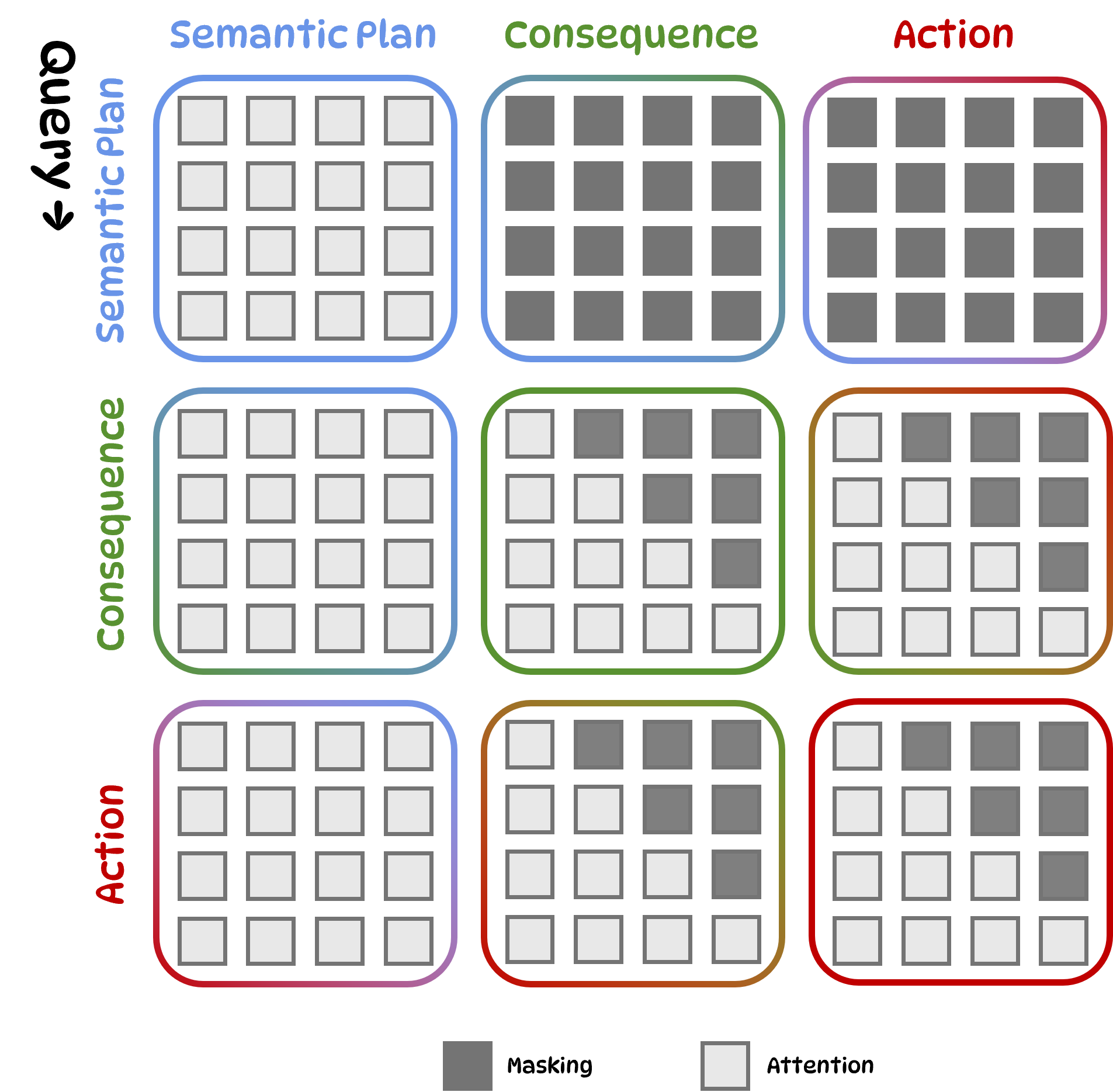}
    \caption{\textbf{Three-stream mask.}
    Rows are queries and columns are key-value tokens; gray cells are masked
    and white cells are visible. Semantic Plan is closed and only attends to
    itself. Action and Consequence follow the same horizon-causal pattern:
    tokens at index $i$ can attend to Semantic Plan and aligned world/action
    tokens up to $i$, while the upper-triangular future block $>i$ is masked.}
    \label{fig:mask}
\end{figure}

The mask defines the causal contract between Action and Consequence. If
joint attention were fully open, Action could exploit future world/action
tokens, and Consequence prediction would become a shortcut reconstruction
problem rather than a test of whether the visible Action explains future
world change. \method therefore uses the structured mask in
Fig.~\ref{fig:mask} to close the intent branch, align Action and
Consequence by horizon index, and block future-position leakage.

Let $\mathcal K(Q)$ denote the key-value tokens visible to query token
$Q$. Semantic Plan tokens are computed before BindFlow from the current
observation, language, and robot state, so they serve only as task
context:
\begin{equation}
    \mathcal K(S) \subseteq \{S\}.
\end{equation}
This prevents Action or Consequence states from leaking back into the
intent representation.

For the $i$-th Action token, \ramp information is already contained in
$A_\tau$ because $A_{\mathrm{src}}$ initializes the Action flow. The
token can only use the Semantic Plan and aligned world/action tokens up
to index $i$, and the $i$-th Consequence token follows the same
horizon-causal rule:
\begin{equation}
    \mathcal K(X^i_\tau)
    \subseteq
    \{S,Z_{\le i,\tau},A_{\le i,\tau}\},
    \qquad X\in\{A,Z\}.
\end{equation}
Thus, each Consequence token predicts the world transition from the same
visible context used to generate the aligned Action token. Its
supervision pressures Action to carry physically meaningful information:
the action should explain the future world change caused by executing it.

\subsection{Objective and Inference}
\label{sec:objective}

\method trains BindFlow with a dual-flow objective. The Action flow
transports the RAMP source toward the demonstration action chunk, while
the Consequence flow transports the history world source toward the
future world-latent target. Both flows are predicted by the same masked
BindFlow generator, so Action learns how to execute and Consequence
checks whether the same visible context explains future world change.

Let $A^\star$ be the demonstration action chunk and $Z^\star$ be the
future world-latent target. For $\tau\sim\mathcal U[0,1]$ and $X\in\{A,Z\}$, the flow states and
transport directions are
\begin{equation}
    X_\tau=(1-\tau)X_{\mathrm{src}}+\tau X^\star,
    \qquad
    \Delta_X=X^\star-X_{\mathrm{src}}.
    \label{eq:flow_state}
\end{equation}
For compact notation, define the masked visible context at horizon index
$i$ as
\begin{equation}
    C^i_\tau =
    (A_{\le i,\tau},Z_{\le i,\tau},S,\tau;\mathcal M).
\end{equation}

The Action and Consequence fields ($X\in\{A,Z\}$) predict the transport
directions toward the demonstration action and the future world latent,
respectively:
\begin{equation}
\mathcal L_X^{\mathrm{flow}}
=
\mathbb E_{\tau}
\left[
\frac{
\sum_{i=1}^{H}w_i
\left\|
v_X^i(C^i_\tau)-\Delta_X^i
\right\|_2^2
}{
\sum_{i=1}^{H}w_i
}
\right].
\label{eq:flow_loss}
\end{equation}

The same horizon weights $w_i$ are used for both flows. Under the
horizon-causal mask, early action and world tokens enter the visible
context of a longer suffix of later predictions. Errors at early indices
therefore have a larger causal footprint: they change the state on which
later controls are generated and the world context from which later
consequences are predicted. The front-loaded weights reflect this
temporal credit structure.

Endpoint losses supervise the integrated predictions:
\begin{equation}
\mathcal L_X^{\mathrm{ep}}
=
\frac{
\sum_{i=1}^{H}w_i
\|\hat X_i-X_i^\star\|_2^2
}{
\sum_{i=1}^{H}w_i
},
\qquad X\in\{A,Z\}.
\label{eq:endpoint_loss}
\end{equation}
The flow losses supervise local vector-field directions, while the
endpoint losses ensure that the integrated trajectories reach the action
and world-latent targets.

The boundary loss penalizes normalized actions outside the valid robot
range $[a_{\min},a_{\max}]$:
\begin{equation}
\begin{split}
\mathcal L_{\mathrm{bound}}
=
\tfrac{1}{H}\textstyle\sum_{i=1}^{H}
\bigl(
&\|[\hat A_i-a_{\max}]_+\|_2^2\\
&+
\|[a_{\min}-\hat A_i]_+\|_2^2
\bigr).
\end{split}
\label{eq:bound_loss}
\end{equation}
The full objective is
\begin{equation}
\begin{split}
\mathcal L
={}&
\mathcal L_A^{\mathrm{flow}}
+
\lambda_Z\mathcal L_Z^{\mathrm{flow}}
+
\lambda_{A\mathrm{ep}}\mathcal L_A^{\mathrm{ep}}\\
&+
\lambda_{Z\mathrm{ep}}\mathcal L_Z^{\mathrm{ep}}
+
\lambda_{\mathrm{bound}}\mathcal L_{\mathrm{bound}}.
\end{split}
\label{eq:full_loss}
\end{equation}

At inference, \method integrates the learned fields from
$A_0=A_{\mathrm{src}}$ and $Z_0=Z_{\mathrm{src}}$ and executes the generated
action chunk under the closed-loop protocol used in evaluation.
\section{Experiments}

\subsection{Experimental Setup}
\label{sec:setup}

\paragraph{LIBERO.}
We evaluate \method on the four standard LIBERO suites: Spatial,
Object, Goal, and Long. Each suite contains 10 language-conditioned
tasks, and we evaluate 50 rollouts per task, resulting in 500 rollouts
per suite. Table~\ref{tab:libero_main} reports publicly available VLA
results together with \method for context. The controlled ablations in
Tables~\ref{tab:world_branch}--\ref{tab:ramp} are run in our codebase;
each variant is trained for 10 epochs under the same task list and
evaluation protocol.

\paragraph{UR5e real-robot drawing.}
We further evaluate physical-detail fidelity on a UR5e drawing setup
with circle, square, and heart tasks. Each task has 10 task-specific
demonstrations, giving 30 demonstrations in total. Every real-robot
method in Table~\ref{tab:real_robot_metrics} is trained once on this
same demonstration set. At inference, each policy predicts a 10-step
action chunk and executes 5 steps before replanning. Each action step
contains planar pen-tip displacement $(\Delta x,\Delta y)$ and a
discrete pen up/down state. The continuous flow objective is applied to
the planar displacement; pen contact is predicted by a binary head and
thresholded by the controller into pen-up or pen-down height. For each
task and method, we report results over 10 rollouts.

\begin{figure}[t]
  \centering
  \begin{subfigure}{0.98\linewidth}
    \centering
    \includegraphics[width=\linewidth]{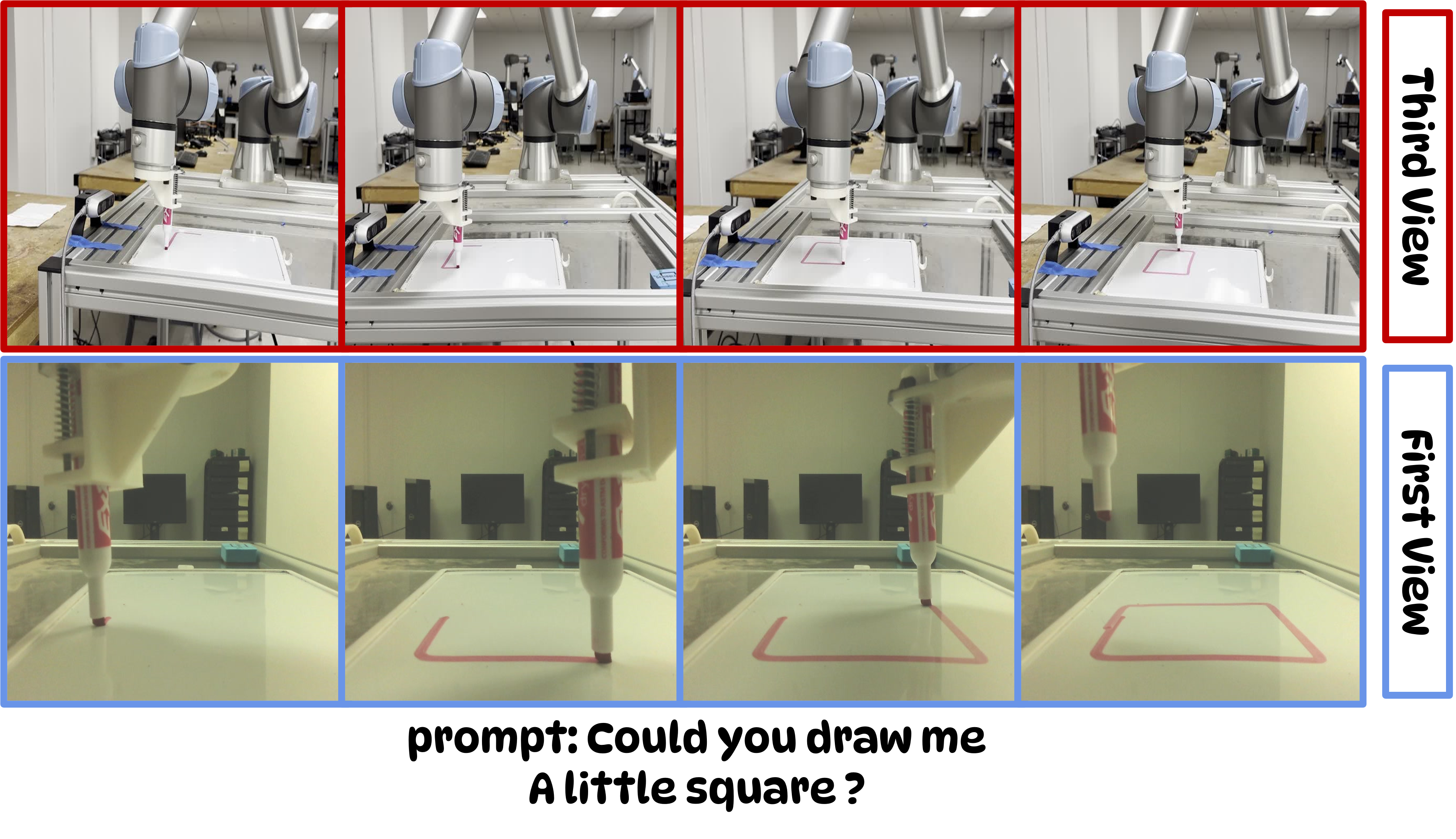}
  \end{subfigure}
  \vspace{0.5ex}
  \begin{subfigure}{0.98\linewidth}
    \centering
    \includegraphics[width=\linewidth]{\detokenize{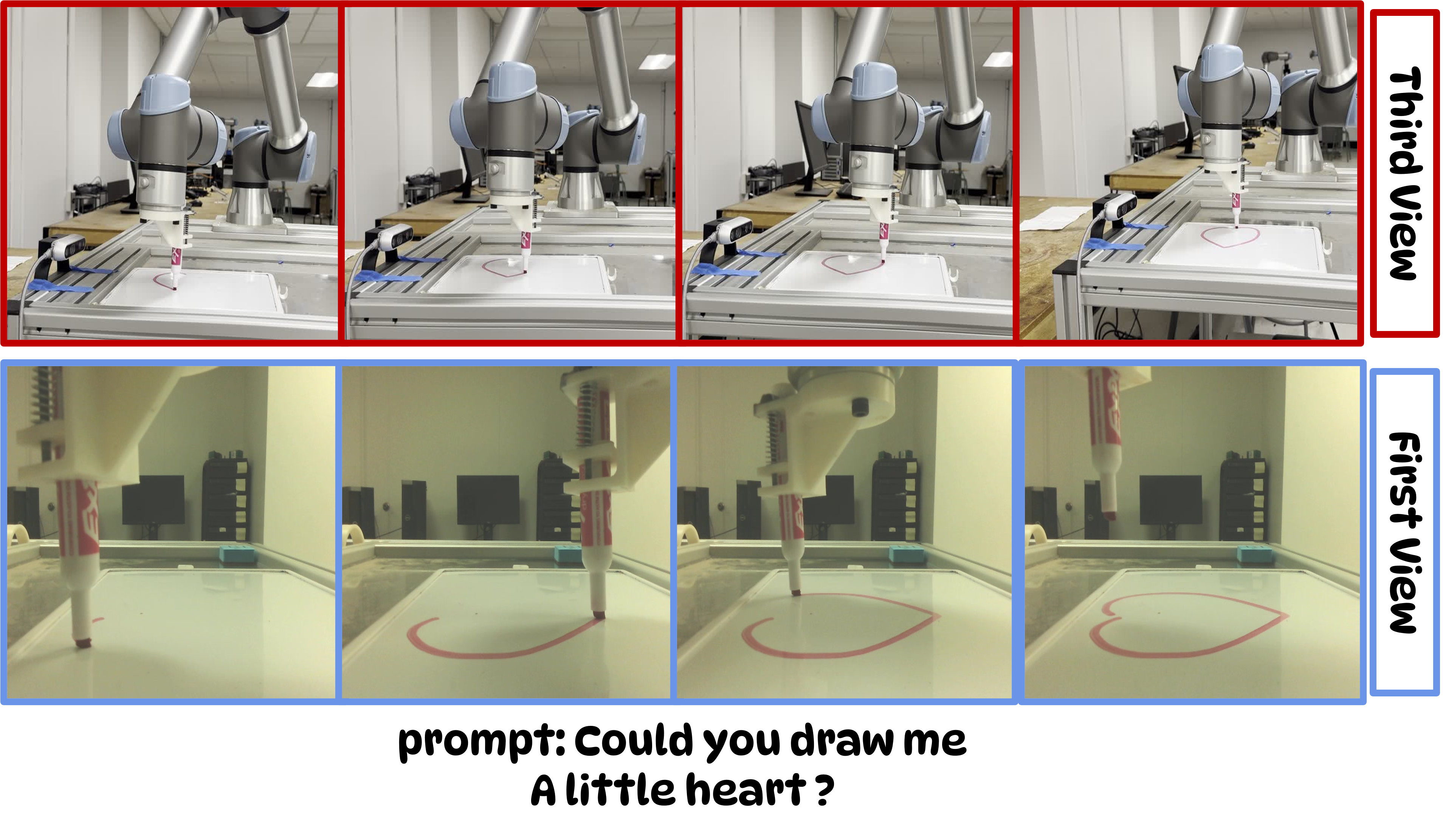}}
  \end{subfigure}
  \caption{\textbf{UR5e real-robot drawing examples.}
  Representative real-robot drawing rollouts visualized from third-view
  and first-view cameras. Additional videos are provided in the
  supplementary material.}
  \label{fig:ur5e_demo}
\end{figure}

\paragraph{Model setup.}
We initialize the planner from SmolVLM-500M-Instruct and randomly
initialize the WorldBind head. The Action and Consequence streams each
predict a horizon of 10 future steps. BindFlow has 12 blocks, hidden
size 512, and 8 attention heads. We use a frozen V-JEPA2.1 ViT-B/16
world encoder with 80M parameters and $384\times384$ input resolution.
The WorldBind head is trained with learning rate $5\times10^{-5}$; the
VLM planner is frozen for the first 1000 optimizer steps and is then
unfrozen with a $0.1\times$ learning-rate multiplier.

\paragraph{Metrics.}
LIBERO performance is reported as task success rate. For UR5e drawing,
success rate alone is not sufficient because a policy can move the pen
while leaving the wrong trace. We therefore use two trajectory metrics.
Given an executed planar trace $P=\{p_i\}_{i=1}^{T}$ and a reference
trace $G=\{g_j\}_{j=1}^{T}$, N-DTW is
\begin{equation}
\mathrm{N\mbox{-}DTW}(P,G)=
\frac{\min_{\pi}\sum_{(i,j)\in\pi}\|p_i-g_j\|_2}
{|\pi|\,d_{\mathrm{bbox}}(G)},
\end{equation}
where $\pi$ is the DTW alignment path and $d_{\mathrm{bbox}}(G)$ is the
diagonal of the reference bounding box. N-DTW measures shape-level
trajectory error while allowing small timing offsets. Mean Drift measures
average geometric deviation over normalized task progress,
\begin{equation}
\mathrm{MeanDrift}(P,G)=\frac{1}{T}\sum_{t=1}^{T}\|p_t-g_t\|_2.
\end{equation}
Lower values indicate better physical trace fidelity.

\subsection{Main Results on LIBERO}
\label{sec:libero_results}

Table~\ref{tab:libero_main} compares \method with recent VLA policies
on the four standard LIBERO suites. With a compact 0.5B-scale planner,
\method achieves 96.3 Avg, matching DD-VLA at 7B and remaining
competitive with much larger 4B--9B models. It also outperforms several
compact baselines by a large margin, including SmolVLA by 7.5 points,
VLA-OS by 10.7 points, UniAct by 18.5 points, and Diffusion Policy by
23.9 points.

The gains are especially clear on long-horizon tasks. \method reaches
92.4 on Long, outperforming $\pi_0$ by 7.2 points, SmolVLA by
15.4 points, and $\pi_0$-FAST by 32.2 points. Together with 97.4 on
Spatial and 98.8 on Object, these results indicate that \method retains
strong spatial and object grounding while improving long-horizon physical
consistency under a small backbone budget.

\begin{table}[t]
\centering
\scriptsize
\setlength{\tabcolsep}{2.2pt}
\renewcommand{\arraystretch}{0.88}
\caption{\textbf{LIBERO comparison.} Publicly reported success rates on
four standard LIBERO suites and our result. The B column reports VLM
backbone scale in billions. Results of $\pi_0$, $\pi_0$-FAST, and
Diffusion Policy are from~\cite{openvlaoft}, \mbox{GR00T-N1}
from~\cite{hume}, UniAct from~\cite{simvla}, and $\pi_{0.5}$
from~\cite{openpi}. $^{\dagger}$Trained from scratch. $^{\ast}$Zero-shot.}
\label{tab:libero_main}
\resizebox{\linewidth}{!}{%
\begin{tabular}{@{}lcrrrrr@{}}
\toprule
Model & B & Spatial & Object & Goal & Long & Avg \\
\midrule
\multicolumn{7}{@{}l}{\emph{Large Models} ($\geq$4B)}\\
UniVLA~\citep{univla} & 7 & 96.5 & 96.8 & 95.6 & 92.0 & 95.2 \\
FlowVLA~\citep{flowvla} & 8.5 & 93.2 & 95.0 & 91.6 & 72.6 & 88.1 \\
UnifiedVLA~\citep{unifiedvla} & 8.5 & 95.4 & 98.8 & 93.6 & 94.0 & 95.5 \\
OpenVLA~\citep{openvla} & 7 & 84.7 & 88.4 & 79.2 & 53.7 & 76.5 \\
OpenVLA-OFT~\citep{openvlaoft} & 7 & 97.6 & 98.4 & 97.9 & 94.5 & 97.1 \\
DD-VLA~\citep{ddvla} & 7 & 97.2 & \textbf{99.4} & 96.8 & 92.2 & 96.4 \\
MemoryVLA~\citep{memoryvla} & 7 & 98.4 & 98.4 & 96.4 & 93.4 & 96.7 \\
PD-VLA~\citep{pdvla} & 7 & 95.5 & 96.7 & 94.9 & 91.7 & 94.7 \\
MolmoAct~\citep{molmoact} & 7 & 87.0 & 95.4 & 87.6 & 77.2 & 86.6 \\
ThinkAct~\citep{thinkact} & 7 & 88.3 & 91.4 & 87.1 & 70.9 & 84.4 \\
CoT-VLA~\citep{cotvla} & 7 & 87.5 & 91.6 & 87.6 & 69.0 & 81.1 \\
WorldVLA~\citep{worldvla} & 7 & 87.6 & 96.2 & 83.4 & 60.0 & 81.8 \\
TraceVLA~\citep{tracevla} & 7 & 84.6 & 85.2 & 75.1 & 54.1 & 74.8 \\
FPC-VLA~\citep{fpcvla} & 7 & 87.0 & 92.0 & 86.2 & 82.2 & 86.9 \\
4D-VLA~\citep{fourdvla} & 4 & 88.9 & 95.2 & 90.9 & 79.1 & 88.6 \\
\midrule
\multicolumn{7}{@{}l}{\emph{Small Models} ($<$4B)}\\
SpatialVLA~\citep{spatialvla} & 3.5 & 88.2 & 89.9 & 78.6 & 55.5 & 78.1 \\
$\pi_0$~\citep{pi0} & 3 & 96.8 & 98.8 & 95.8 & 85.2 & 94.2 \\
$\pi_0$-FAST~\citep{pi0fast} & 3 & 96.4 & 96.8 & 88.6 & 60.2 & 85.5 \\
$\pi_{0.5}$~\citep{pi05} & 3 & \textbf{98.8} & 98.2 & \textbf{98.0} & 92.4 & 96.9 \\
NORA-Long~\citep{nora} & 3 & 92.2 & 95.4 & 89.4 & 74.6 & 87.9 \\
SmolVLA~\citep{smolvla} & 2.2 & 93.0 & 94.0 & 91.0 & 77.0 & 88.8 \\
GR00T-N1~\citep{gr00t} & 2 & 94.4 & 97.6 & 93.0 & 90.6 & 93.9 \\
GraspVLA$^{\ast}$~\citep{graspvla} & 1.8 & -- & 94.1 & 91.2 & 82.0 & -- \\
FLOWER~\citep{flower} & 1 & 97.5 & 99.1 & 96.1 & 94.9 & 96.9 \\
\midrule
\multicolumn{7}{@{}l}{\emph{Tiny Models} ($<$1B)}\\
X-VLA~\citep{xvla} & 0.9 & 98.2 & 98.6 & 97.8 & \textbf{97.6} & \textbf{98.1} \\
Seer\smash{$^{\dagger}$}~\citep{seer} & 0.3 & -- & -- & -- & 78.7 & -- \\
VLA-OS~\citep{vlaos} & 0.5 & 87.0 & 96.5 & 92.7 & 66.0 & 85.6 \\
UniAct~\citep{uniact} & 0.5 & 77.0 & 87.0 & 77.0 & 70.0 & 77.8 \\
Diffusion Policy\smash{$^{\dagger}$}~\citep{diffusionpolicy} & -- & 78.3 & 92.5 & 68.3 & 50.5 & 72.4 \\
\textbf{\method} & 0.5 & 97.4 & 98.8 & 96.6 & 92.4 & 96.3 \\
\bottomrule
\end{tabular}%
}
\end{table}

\subsection{Ablation Studies}
\label{sec:ablations}

All ablations are controlled variants of full \method. We keep the planner, action horizon, task list, training
schedule, and evaluation protocol fixed, and
remove or replace only the component being tested.

\paragraph{Consequence grounding.}
Table~\ref{tab:world_branch} tests whether the gain comes from
future-world supervision or merely from a larger action head. Removing
the Consequence stream gives 91.1 Avg. Increasing the action head from
83M to 187.6M parameters (hidden size 512 to 768) only improves Avg to 91.5. In contrast,
\method reaches 96.3 with a 111M head, improving Goal and Long by
5.6 and 6.2 points over the wider action-only variant. This shows that
the gain comes from coupling action generation with future world-latent
prediction, not from head capacity.

\begin{table}[t]
\centering
\scriptsize
\setlength{\tabcolsep}{2.0pt}
\caption{\textbf{Controlled ablation: Consequence grounding.}
Starting from full \method, we remove the Consequence stream. The wide
action-only variant controls for head capacity.}
\label{tab:world_branch}
\begin{tabular}{lcrrrrr}
\toprule
Method & Head & Spatial & Object & Goal & Long & Avg \\
\midrule
WorldBind w/o Consequence & 83M & 93.2 & 95.4 & 90.8 & 84.8 & 91.1 \\
WorldBind w/o Consequence (wide) & 187.6M & 93.2 & 95.4 & 91.0 & 86.2 & 91.5 \\
\method & 111M & \textbf{97.4} & \textbf{98.8} & \textbf{96.6} & \textbf{92.4} & \textbf{96.3} \\
\bottomrule
\end{tabular}
\end{table}

\paragraph{Three-stream mask.}
Table~\ref{tab:interaction} removes only the structured stream/horizon mask
while keeping the same BindFlow joint-attention architecture. Without
the mask, future world/action positions become visible and the Semantic
Plan is no longer a closed intent anchor. Performance drops to 90.5 Avg,
with Long falling to 78.8. Restoring the mask improves Avg by
5.8 points and Long by 13.6 points, showing that joint attention needs
explicit information boundaries to avoid shortcut dependencies in
long-horizon execution.

\begin{table}[t]
\centering
\small
\setlength{\tabcolsep}{4.0pt}
\caption{\textbf{Controlled ablation: Three-stream mask.}
Starting from full \method, we remove only the structured stream/horizon
mask. Both rows use \ramp and 6 generation steps; ``w/o mask'' keeps
BindFlow joint attention.}
\label{tab:interaction}
\begin{tabular}{lccccc}
\toprule
Method & Spatial & Object & Goal & Long & Avg \\
\midrule
BindFlow w/o mask & 95.2 & 96.4 & 91.4 & 78.8 & 90.5 \\
BindFlow & \textbf{97.4} & \textbf{98.8} & \textbf{96.6} & \textbf{92.4} & \textbf{96.3} \\
\bottomrule
\end{tabular}
\end{table}

\paragraph{RAMP initialization.}
Table~\ref{tab:ramp} compares different Action sources under the same
BindFlow generator. A pure noise prior starts far from structured robot
motion and reaches only 75.6 Avg. An action-memory prior improves to
86.3 Avg, but can propagate stale history. RAMP achieves 96.3 Avg,
improving over noise and action memory by 20.7 and 10.0 points,
respectively. The largest gain appears on Long, where RAMP improves
over noise by 34.2 points and over action memory by 14.6 points,
highlighting the importance of reliability-aware initialization for
extended execution.

\begin{table}[t]
\centering
\small
\setlength{\tabcolsep}{3.5pt}
\caption{\textbf{Controlled ablation: RAMP initialization.}
Starting from full \method, we replace only the Action source. All rows
use the same BindFlow generator and 6-step generation budget.}
\label{tab:ramp}
\begin{tabular}{lccccc}
\toprule
Prior & Spatial & Object & Goal & Long & Avg \\
\midrule
Noise prior & 82.8 & 85.2 & 76.2 & 58.2 & 75.6 \\
Action-memory prior & 89.4 & 91.6 & 86.4 & 77.8 & 86.3 \\
RAMP prior & \textbf{97.4} & \textbf{98.8} & \textbf{96.6} & \textbf{92.4} & \textbf{96.3} \\
\bottomrule
\end{tabular}
\end{table}

\subsection{Real-Robot Physical Trace Evaluation}
\label{sec:real_robot}

\begin{figure}[t]
  \centering
  \includegraphics[width=1\linewidth]{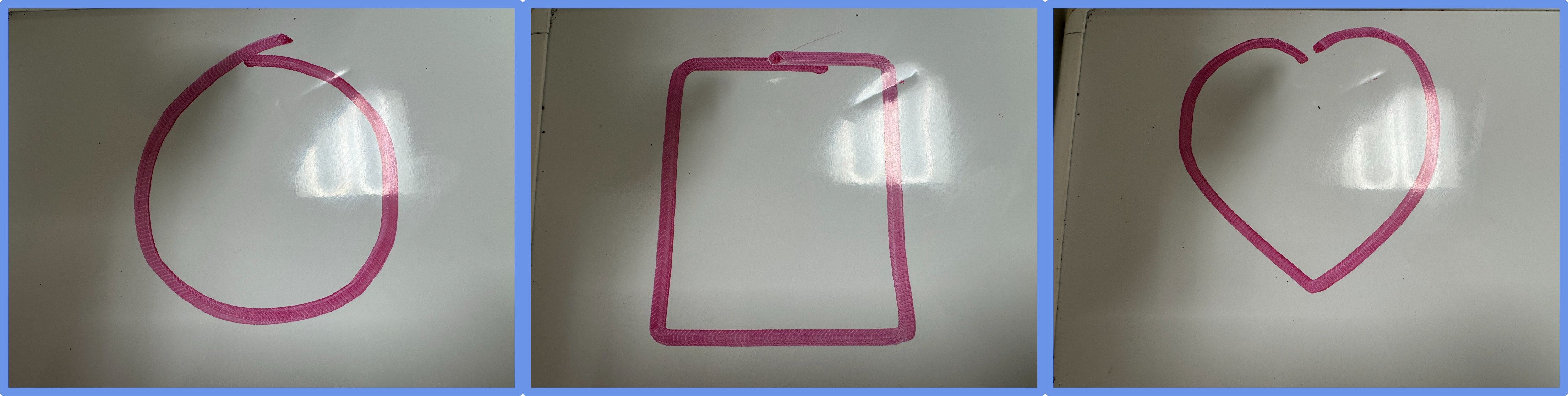}
  \caption{\textbf{WorldBind real-robot drawing examples.}
  Representative UR5e executions of \method on the circle, square, and
  heart tasks. The board traces show the physical marks left by the
  executed policy.}
  \label{fig:worldbind_board}
\end{figure}

\begin{figure}[t]
  \centering
  \includegraphics[width=1\linewidth]{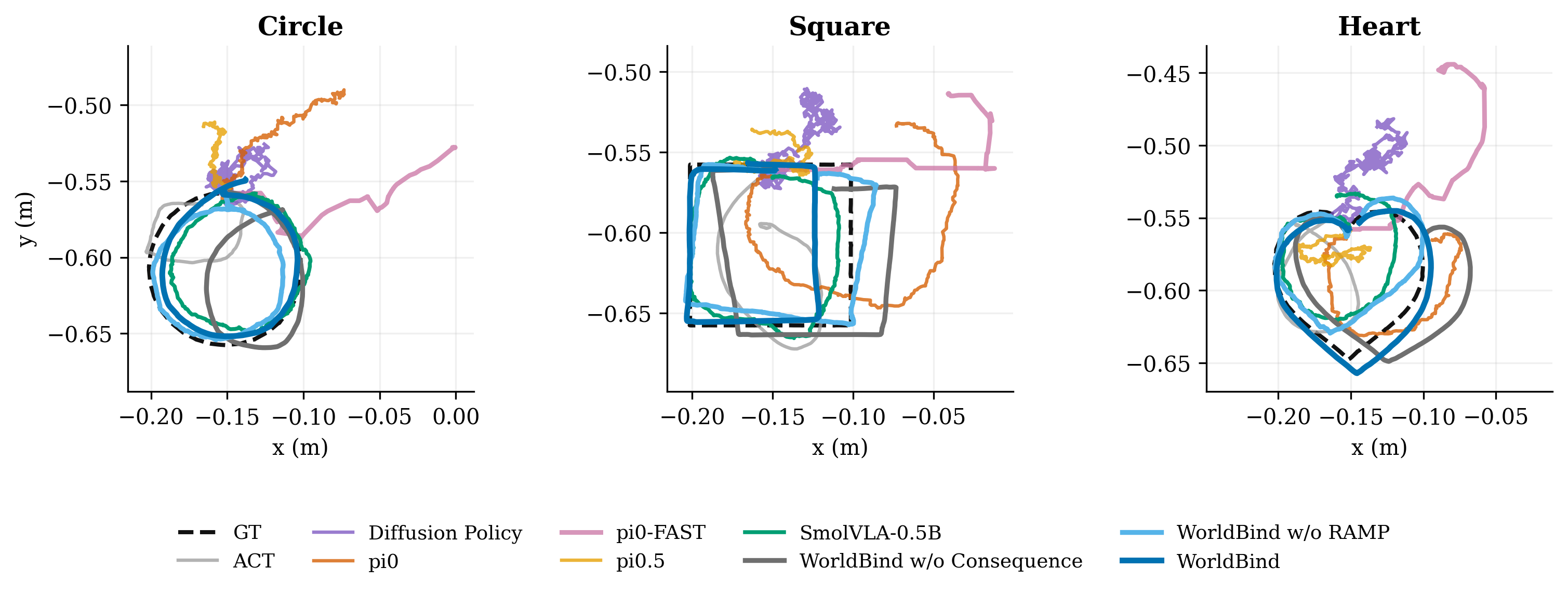}
  \caption{\textbf{Representative real-robot trace overlays.}
  One rollout per method is overlaid for each drawing task. The dashed
  curve denotes the reference trace. Quantitative results are averaged
  over 10 rollouts per task and reported in
  Table~\ref{tab:real_robot_metrics}.}
  \label{fig:trace_overlay}
\end{figure}

The UR5e drawing benchmark tests physical trace fidelity, not just pen
motion. Fig.~\ref{fig:ur5e_demo} shows representative third-view and
first-view executions. Fig.~\ref{fig:worldbind_board} shows
WorldBind's board traces, and Fig.~\ref{fig:trace_overlay} overlays one
rollout per method. Table~\ref{tab:real_robot_metrics} reports averages
over 10 rollouts per task.

\begin{table}[t]
\centering
\scriptsize
\setlength{\tabcolsep}{3.5pt}
\renewcommand{\arraystretch}{0.9}
\caption{\textbf{Real-robot physical trace metrics.}
Results are averaged over circle, square, and heart tasks with
10 rollouts per task. N-DTW and Mean Drift measure trace error; lower is
better.}
\label{tab:real_robot_metrics}
\resizebox{\linewidth}{!}{%
\begin{tabular}{lccc}
\toprule
Model & Steps & \ndtw $\downarrow$ & Mean Drift (cm) $\downarrow$ \\
\midrule
ACT & 1 & 0.141 & 3.02 \\
Diffusion Policy & 8 & 0.344 & 6.83 \\
$\pi_0$ & 10 & 0.334 & 5.71 \\
$\pi_0$-FAST & 10 & 0.425 & 9.14 \\
$\pi_{0.5}$ & 10 & 0.298 & 5.14 \\
SmolVLA-0.5B & 10 & 0.055 & 1.15 \\
\midrule
WorldBind w/o Consequence & 6 & 0.115 & 2.27 \\
WorldBind w/o RAMP & 6 & 0.049 & 1.09 \\
\textbf{WorldBind} & 6 & \textbf{0.037} & \textbf{0.85} \\
\bottomrule
\end{tabular}%
}
\end{table}

WorldBind achieves the lowest trace error, with 0.037 N-DTW and
0.85 cm Mean Drift. Compared with the strongest external baseline,
SmolVLA-0.5B, WorldBind reduces N-DTW from 0.055 to 0.037 and Mean Drift
from 1.15 cm to 0.85 cm, corresponding to 32.7\% and 26.1\% relative
improvements. ACT remains bounded but visibly deforms the target shapes,
giving 0.141 N-DTW and 3.02 cm Mean Drift. Diffusion Policy and the
$\pi_0$ family often reach the workspace but fail to preserve trace
geometry, producing higher errors of 0.298--0.425 N-DTW
and 5.14--9.14 cm Mean Drift.

The final rows isolate the two WorldBind components on the real robot.
Removing the Consequence stream increases error to 0.115 N-DTW and
2.27 cm Mean Drift, showing that action prediction without future-world
grounding does not sufficiently constrain the physical trace. Removing
RAMP gives a smaller degradation to 0.049 N-DTW and 1.09 cm Mean Drift.
Thus, consequence grounding provides the main physical supervision, while
RAMP further improves few-demonstration control by initializing the
action flow from reliability-filtered motion memory.
\section{Conclusion}

WorldBind makes VLA actions consequence-aware through a masked generator
that learns from latent transition supervision while the Action stream
uses only legal context. Combined with RAMP, it turns few-step action
generation into reliability-filtered refinement and improves both LIBERO
execution and UR5e trace fidelity. These results show that future-world
supervision can ground actions during training without becoming an
inference-time shortcut. WorldBind provides a practical interface from
semantic intent to physically grounded action.

\paragraph{Limitations.}
Our real-robot study covers planar drawing only; contact-rich
manipulation such as grasping or drawer opening is evaluated only in
simulation (LIBERO), and LIBERO-Plus,
SimplerEnv, and CALVIN remain to be tested.
Table~\ref{tab:libero_main} uses published numbers rather than re-runs,
our results come from a single training seed, we do not report
wall-clock latency, and we have not yet analyzed what the consequence
latents and the reliability map $\rho_\psi$ learn.

\section*{Acknowledgments and Disclosure of Funding}
We thank the College of Smart Agriculture (College of Artificial
Intelligence), Nanjing Agricultural University, for supporting this work.
The authors declare no competing interests.

\ifcsname nolinenumbers\endcsname
\nolinenumbers
\fi
\clearpage
{%
    \small
    \bibliographystyle{ieeenat_fullname}
    \bibliography{main}

\begin{thebibliography}{75}
\providecommand{\natexlab}[1]{#1}
\providecommand{\url}[1]{\texttt{#1}}
\expandafter\ifx\csname urlstyle\endcsname\relax
  \providecommand{\doi}[1]{doi: #1}\else
  \providecommand{\doi}{doi: \begingroup \urlstyle{rm}\Url}\fi

\bibitem[Black et~al.(2025{\natexlab{a}})Black, Brown, Darpinian, Dhabalia,
  Driess, Esmail, Equi, Finn, Fusai, Galliker, et~al.]{pi05}
Kevin Black, Noah Brown, James Darpinian, Karan Dhabalia, Danny Driess, Adnan
  Esmail, Michael~Robert Equi, Chelsea Finn, Niccolo Fusai, Manuel~Y. Galliker,
  et~al.
\newblock {$\pi_{0.5}$}: a vision-language-action model with open-world
  generalization.
\newblock In \emph{Conference on Robot Learning}, 2025{\natexlab{a}}.

\bibitem[Black et~al.(2025{\natexlab{b}})Black, Brown, Driess, Esmail, Equi,
  Finn, Fusai, Groom, Hausman, Ichter, et~al.]{pi0}
Kevin Black, Noah Brown, Danny Driess, Adnan Esmail, Michael~Robert Equi,
  Chelsea Finn, Niccolo Fusai, Lachy Groom, Karol Hausman, Brian Ichter, et~al.
\newblock {$\pi_0$}: A vision-language-action flow model for general robot
  control.
\newblock In \emph{Robotics: Science and Systems}, 2025{\natexlab{b}}.

\bibitem[Brohan et~al.(2023)Brohan, Brown, Carbajal, Chebotar, Chen,
  Choromanski, Ding, Driess, Dubey, Finn, et~al.]{rt2}
Anthony Brohan, Noah Brown, Justice Carbajal, Yevgen Chebotar, Xi Chen,
  Krzysztof Choromanski, Tianli Ding, Danny Driess, Avinava Dubey, Chelsea
  Finn, et~al.
\newblock {RT-2}: Vision-language-action models transfer web knowledge to
  robotic control.
\newblock In \emph{Conference on Robot Learning}, 2023.

\bibitem[Bu et~al.(2025)Bu, Yang, Cai, Gao, Ren, Yao, Luo, and Li]{univla}
Qingwen Bu, Yanting Yang, Jisong Cai, Shenyuan Gao, Guanghui Ren, Maoqing Yao,
  Ping Luo, and Hongyang Li.
\newblock Learning to act anywhere with task-centric latent actions.
\newblock In \emph{Robotics: Science and Systems}, 2025.

\bibitem[Cen et~al.(2025)Cen, Yu, Yuan, Jiang, Huang, Guo, Li, Song, Luo, Wang,
  et~al.]{worldvla}
Jun Cen, Chaohui Yu, Hangjie Yuan, Yuming Jiang, Siteng Huang, Jiayan Guo, Xin
  Li, Yibing Song, Hao Luo, Fan Wang, et~al.
\newblock {WorldVLA}: Towards autoregressive action world model, 2025.
\newblock arXiv preprint arXiv:2506.21539.

\bibitem[Cen et~al.(2026)Cen, Huang, Yuan, Li, Yuan, Yu, Hou, Jiang, Guo, Li,
  et~al.]{rynnvla}
Jun Cen, Siteng Huang, Yuqian Yuan, Kehan Li, Hangjie Yuan, Chaohui Yu, Bohan
  Hou, Yuming Jiang, Jiayan Guo, Xin Li, et~al.
\newblock {WorldVLA}: A unified vision-language-action and world model.
\newblock In \emph{Advances in Neural Information Processing Systems}, 2026.

\bibitem[Chen et~al.(2026)Chen, Wang, Chen, Chen, Gao, Tang, Li, Liu, Yao, Li,
  et~al.]{lawam}
Jialei Chen, Kai Wang, Kang Chen, Shuaihang Chen, Feng Gao, Wenhao Tang,
  Zhiyuan Li, Weilin Liu, Zhuyu Yao, Boxun Li, et~al.
\newblock {LaWAM}: Latent world action models for efficient dynamics-aware
  robot policies.
\newblock In \emph{Conference on Robot Learning}, 2026.

\bibitem[Chi et~al.(2023)Chi, Feng, Du, Xu, Cousineau, Burchfiel, and
  Song]{diffusionpolicy}
Cheng Chi, Siyuan Feng, Yilun Du, Zhenjia Xu, Eric Cousineau, Benjamin
  Burchfiel, and Shuran Song.
\newblock Diffusion policy: Visuomotor policy learning via action diffusion.
\newblock In \emph{Robotics: Science and Systems}, 2023.

\bibitem[Deng et~al.(2025)Deng, Yan, Wei, Ma, Yang, Chen, Zhang, Yang, Zhang,
  Cui, et~al.]{graspvla}
Shengliang Deng, Mi Yan, Songlin Wei, Haixin Ma, Yuxin Yang, Jiayi Chen, Zhiqi
  Zhang, Taoyu Yang, Xuheng Zhang, Heming Cui, et~al.
\newblock {GraspVLA}: a grasping foundation model pre-trained on billion-scale
  synthetic action data.
\newblock In \emph{Conference on Robot Learning}, pages 1004--1029, 2025.

\bibitem[Du et~al.(2023)Du, Yang, Dai, Dai, Nachum, Tenenbaum, Schuurmans, and
  Abbeel]{unipi}
Yilun Du, Sherry Yang, Bo Dai, Hanjun Dai, Ofir Nachum, Joshua Tenenbaum, Dale
  Schuurmans, and Pieter Abbeel.
\newblock Learning universal policies via text-guided video generation.
\newblock In \emph{Advances in Neural Information Processing Systems}, 2023.

\bibitem[Fang et~al.(2026)Fang, Duan, Clay, Wang, Liu, Huang, Fan, Tsai, Chen,
  Wang, et~al.]{molmoact2}
Haoquan Fang, Jiafei Duan, Donovan Clay, Sam Wang, Shuo Liu, Weikai Huang,
  Xiang Fan, Wei-Chuan Tsai, Shirui Chen, Yi~Ru Wang, et~al.
\newblock {MolmoAct2}: Action reasoning models for real-world deployment.
\newblock In \emph{Conference on Robot Learning}, 2026.

\bibitem[Feng et~al.(2026)Feng, Zhao, Ma, Xia, Du, Wang, and
  Xu]{seewhatmatters}
Yixu Feng, Zinan Zhao, Yanxiang Ma, Chenghao Xia, Chengbin Du, Yunke Wang, and
  Chang Xu.
\newblock See what matters: Differentiable grid sample pruning for
  generalizable vision-language-action model.
\newblock In \emph{International Conference on Machine Learning}, 2026.

\bibitem[Florence et~al.(2021)Florence, Lynch, Zeng, Ramirez, Wahid, Downs,
  Wong, Lee, Mordatch, and Tompson]{ibc}
Pete Florence, Corey Lynch, Andy Zeng, Oscar Ramirez, Ayzaan Wahid, Laura
  Downs, Adrian Wong, Johnny Lee, Igor Mordatch, and Jonathan Tompson.
\newblock Implicit behavioral cloning.
\newblock In \emph{Conference on Robot Learning}, 2021.

\bibitem[Gao et~al.(2025)Gao, Liu, Chi, Huang, Fei, Hou, Zhang, Lin, Fang, and
  Shao]{vlaos}
Chongkai Gao, Zixuan Liu, Zhenghao Chi, Junshan Huang, Xin Fei, Yiwen Hou,
  Yuxuan Zhang, Yudi Lin, Zhirui Fang, and Lin Shao.
\newblock {VLA-OS}: Structuring and dissecting planning representations and
  paradigms in vision-language-action models.
\newblock In \emph{Advances in Neural Information Processing Systems}, 2025.

\bibitem[Ho et~al.(2020)Ho, Jain, and Abbeel]{ddpm}
Jonathan Ho, Ajay Jain, and Pieter Abbeel.
\newblock Denoising diffusion probabilistic models.
\newblock In \emph{Advances in Neural Information Processing Systems}, 2020.

\bibitem[Huang et~al.(2025)Huang, Wu, Chen, Wang, and Yang]{thinkact}
Chi-Pin Huang, Yueh-Hua Wu, Min-Hung Chen, Yu-Chiang~Frank Wang, and Fu-En
  Yang.
\newblock {ThinkAct}: Vision-language-action reasoning via reinforced visual
  latent planning.
\newblock In \emph{Advances in Neural Information Processing Systems}, 2025.

\bibitem[Hung et~al.(2025)Hung, Sun, Hong, Zadeh, Li, Tan, Majumder, and
  Poria]{nora}
Chia-Yu Hung, Qi Sun, Pengfei Hong, Amir Zadeh, Chuan Li, U-Xuan Tan, Navonil
  Majumder, and Soujanya Poria.
\newblock {NORA}: A small open-sourced generalist vision language action model
  for embodied tasks, 2025.
\newblock arXiv preprint arXiv:2504.19854.

\bibitem[Jia et~al.(2026)Jia, Li, Chen, An, Hu, Li, Guo, and Yang]{a2a}
Jindou Jia, Gen Li, Xiangyu Chen, Tuo An, Yuxuan Hu, Jingliang Li, Xinying Guo,
  and Jianfei Yang.
\newblock Action-to-action flow matching.
\newblock In \emph{Robotics: Science and Systems}, 2026.

\bibitem[Kim et~al.(2024)Kim, Pertsch, Karamcheti, Xiao, Balakrishna, Nair,
  Rafailov, Foster, Lam, Sanketi, et~al.]{openvla}
Moo~Jin Kim, Karl Pertsch, Siddharth Karamcheti, Ted Xiao, Ashwin Balakrishna,
  Suraj Nair, Rafael Rafailov, Ethan Foster, Grace Lam, Pannag Sanketi, et~al.
\newblock {OpenVLA}: An open-source vision-language-action model.
\newblock In \emph{Conference on Robot Learning}, 2024.

\bibitem[Kim et~al.(2025)Kim, Finn, and Liang]{openvlaoft}
Moo~Jin Kim, Chelsea Finn, and Percy Liang.
\newblock Fine-tuning vision-language-action models: Optimizing speed and
  success.
\newblock In \emph{Robotics: Science and Systems}, 2025.

\bibitem[Kim et~al.(2026)Kim, Gao, Lin, Lin, Ge, Lam, Liang, Song, Liu, Finn,
  et~al.]{cosmospolicy}
Moo~Jin Kim, Yihuai Gao, Tsung-Yi Lin, Yen-Chen Lin, Yunhao Ge, Grace Lam,
  Percy Liang, Shuran Song, Ming-Yu Liu, Chelsea Finn, et~al.
\newblock {Cosmos Policy}: Fine-tuning video models for visuomotor control and
  planning.
\newblock In \emph{International Conference on Learning Representations}, 2026.

\bibitem[Lee et~al.(2026)Lee, Duan, Fang, Deng, Liu, Li, Fang, Zhang, Wang,
  Lee, et~al.]{molmoact}
Jason Lee, Jiafei Duan, Haoquan Fang, Yuquan Deng, Shuo Liu, Boyang Li, Bohan
  Fang, Jieyu Zhang, Yi~Ru Wang, Sangho Lee, et~al.
\newblock {MolmoAct}: Action reasoning models that can reason in space.
\newblock In \emph{IEEE International Conference on Robotics and Automation},
  2026.

\bibitem[Li et~al.(2026{\natexlab{a}})Li, Zhang, Luo, Yang, Wang, Zhang, Yu,
  Gao, Xue, Zhou, et~al.]{causalwm}
Lin Li, Qihang Zhang, Yiming Luo, Shuai Yang, Ruilin Wang, Luyao Zhang, Mingrui
  Yu, Zelin Gao, Nan Xue, Boyu Zhou, et~al.
\newblock Causal world modeling for robot control.
\newblock In \emph{Robotics: Science and Systems}, 2026{\natexlab{a}}.

\bibitem[Li et~al.(2026{\natexlab{b}})Li, Liu, Li, Tong, Shao, and
  Nie]{consisvla4d}
Wei Li, Jizhihui Liu, Yixing Li, Junwen Tong, Rui Shao, and Liqiang Nie.
\newblock {ConsisVLA-4D}: Advancing spatiotemporal consistency in efficient
  {3D}-perception and {4D}-reasoning for robotic manipulation.
\newblock In \emph{Proceedings of the IEEE/CVF Conference on Computer Vision
  and Pattern Recognition}, 2026{\natexlab{b}}.

\bibitem[Liang et~al.(2026)Liang, Li, Yang, Wu, Mao, Pei, Nian, Zhou, Yang,
  Pang, et~al.]{ddvla}
Zhixuan Liang, Yizhuo Li, Tianshuo Yang, Chengyue Wu, Sitong Mao, Liuao Pei,
  Tian Nian, Shunbo Zhou, Xiaokang Yang, Jiangmiao Pang, et~al.
\newblock Discrete diffusion {VLA}: Bringing discrete diffusion to action
  decoding in vision-language-action policies.
\newblock In \emph{International Conference on Machine Learning}, 2026.

\bibitem[Lin et~al.(2026)Lin, Taherin, Akbari, Akbari, Lu, Chen, Padir, Yang,
  Srinivasa, Lin, et~al.]{vote}
Juyi Lin, Amir Taherin, Arash Akbari, Arman Akbari, Lei Lu, Guangyu Chen,
  Taskin Padir, Xiaomeng Yang, Jayanth Srinivasa, Xue Lin, et~al.
\newblock Vision-language-action model optimization for real-time robotic
  manipulation.
\newblock In \emph{International Conference on Artificial Neural Networks},
  2026.

\bibitem[Ling et~al.(2026)Ling, Lian, Li, Jiang, Zhang, Jiang, Liu, Liu, and
  Zhang]{gta}
Yiran Ling, Qing Lian, Jinghang Li, Qing Jiang, Tianming Zhang, Xiaoke Jiang,
  Chuanxiu Liu, Jie Liu, and Lei Zhang.
\newblock {Guide, Think, Act}: Interactive embodied reasoning in
  vision-language-action models, 2026.
\newblock arXiv preprint arXiv:2605.13632.

\bibitem[Lipman et~al.(2023)Lipman, Chen, Ben-Hamu, Nickel, and
  Le]{flowmatching}
Yaron Lipman, Ricky T.~Q. Chen, Heli Ben-Hamu, Maximilian Nickel, and Matthew
  Le.
\newblock Flow matching for generative modeling.
\newblock In \emph{International Conference on Learning Representations}, 2023.

\bibitem[Liu et~al.(2023)Liu, Gong, and Liu]{rectifiedflow}
Xingchao Liu, Chengyue Gong, and Qiang Liu.
\newblock Flow straight and fast: Learning to generate and transfer data with
  rectified flow.
\newblock In \emph{International Conference on Learning Representations}, 2023.

\bibitem[Liu et~al.(2026)Liu, Ding, Jiang, Wang, Song, Lin, Zhao, Zhang,
  Zhuang, Zhao, et~al.]{mmadavla}
Yang Liu, Pengxiang Ding, Tengyue Jiang, Xudong Wang, Wenxuan Song, Minghui
  Lin, Han Zhao, Hongyin Zhang, Zifeng Zhuang, Wei Zhao, et~al.
\newblock {MMaDA-VLA}: Large diffusion vision-language-action model with
  unified multi-modal instruction and generation.
\newblock In \emph{Proceedings of the 34th ACM International Conference on
  Multimedia}, 2026.

\bibitem[Lu et~al.(2022)Lu, Zhou, Bao, Chen, Li, and Zhu]{dpmsolver}
Cheng Lu, Yuhao Zhou, Fan Bao, Jianfei Chen, Chongxuan Li, and Jun Zhu.
\newblock {DPM-Solver}: A fast {ODE} solver for diffusion probabilistic model
  sampling in around 10 steps.
\newblock In \emph{Advances in Neural Information Processing Systems}, 2022.

\bibitem[Luo et~al.(2026{\natexlab{a}})Luo, Zhang, Feng, Zheng, Xu, Xu, Xi, Fu,
  and Lu]{beingh07}
Hao Luo, Wanpeng Zhang, Yicheng Feng, Sipeng Zheng, Haiweng Xu, Chaoyi Xu,
  Ziheng Xi, Yuhui Fu, and Zongqing Lu.
\newblock {Being-H0.7}: A latent world-action model from egocentric videos,
  2026{\natexlab{a}}.
\newblock arXiv preprint arXiv:2605.00078.

\bibitem[Luo et~al.(2026{\natexlab{b}})Luo, Chen, Liang, Wang, and Li]{simvla}
Yuankai Luo, Woping Chen, Tong Liang, Baiqiao Wang, and Zhenguo Li.
\newblock {SimVLA}: A simple {VLA} baseline for robotic manipulation,
  2026{\natexlab{b}}.
\newblock arXiv preprint arXiv:2602.18224.

\bibitem[Ma et~al.(2026)Ma, Zheng, Wang, Jiang, Cui, Liang, and Yang]{dit4dit}
Teli Ma, Jia Zheng, Zifan Wang, Chunli Jiang, Andy Cui, Junwei Liang, and Shuo
  Yang.
\newblock {DiT4DiT}: Jointly modeling video dynamics and actions for
  generalizable robot control, 2026.
\newblock arXiv preprint arXiv:2603.10448.

\bibitem[{NVIDIA} et~al.(2025){NVIDIA}, Bjorck, Casta{\~n}eda, Cherniadev, Da,
  Ding, Fan, Fang, Fox, Hu, et~al.]{gr00t}
{NVIDIA}, Johan Bjorck, Fernando Casta{\~n}eda, Nikita Cherniadev, Xingye Da,
  Runyu Ding, Linxi Fan, Yu Fang, Dieter Fox, Fengyuan Hu, et~al.
\newblock {GR00T N1}: An open foundation model for generalist humanoid robots,
  2025.
\newblock arXiv preprint arXiv:2503.14734.

\bibitem[Pertsch et~al.(2025)Pertsch, Stachowicz, Ichter, Driess, Nair, Vuong,
  Mees, Finn, and Levine]{pi0fast}
Karl Pertsch, Kyle Stachowicz, Brian Ichter, Danny Driess, Suraj Nair, Quan
  Vuong, Oier Mees, Chelsea Finn, and Sergey Levine.
\newblock {FAST}: Efficient action tokenization for vision-language-action
  models.
\newblock In \emph{Robotics: Science and Systems}, 2025.

\bibitem[{Physical Intelligence}(2025)]{openpi}
{Physical Intelligence}.
\newblock {openpi}.
\newblock \url{https://github.com/Physical-Intelligence/openpi}, 2025.

\bibitem[Qu et~al.(2025)Qu, Song, Chen, Yao, Ye, Gu, Wang, Ding, Zhao, Wang,
  et~al.]{spatialvla}
Delin Qu, Haoming Song, Qizhi Chen, Yuanqi Yao, Xinyi Ye, Jiayuan Gu, Zhigang
  Wang, Yan Ding, Bin Zhao, Dong Wang, et~al.
\newblock {SpatialVLA}: Exploring spatial representations for
  visual-language-action models.
\newblock In \emph{Robotics: Science and Systems}, 2025.

\bibitem[Reuss et~al.(2025)Reuss, Zhou, R{\"u}hle, Ya{\u{g}}murlu, Otto, and
  Lioutikov]{flower}
Moritz Reuss, Hongyi Zhou, Marcel R{\"u}hle, {\"O}mer~Erdin{\c{c}}
  Ya{\u{g}}murlu, Fabian Otto, and Rudolf Lioutikov.
\newblock {FLOWER}: Democratizing generalist robot policies with efficient
  vision-language-flow models.
\newblock In \emph{Conference on Robot Learning}, 2025.

\bibitem[Salimans and Ho(2022)]{progressivedistill}
Tim Salimans and Jonathan Ho.
\newblock Progressive distillation for fast sampling of diffusion models.
\newblock In \emph{International Conference on Learning Representations}, 2022.

\bibitem[Shi et~al.(2026{\natexlab{a}})Shi, Li, Xie, Wang, Zhou, Wang, Zhang,
  Luo, and Huang]{memoryvlapp}
Hao Shi, Weiye Li, Bin Xie, Yulin Wang, Renping Zhou, Tiancai Wang, Xiangyu
  Zhang, Ping Luo, and Gao Huang.
\newblock {MemoryVLA++}: Temporal modeling via memory and imagination in
  vision-language-action models, 2026{\natexlab{a}}.
\newblock arXiv preprint arXiv:2606.09827.

\bibitem[Shi et~al.(2026{\natexlab{b}})Shi, Xie, Liu, Sun, Liu, Wang, Zhou,
  Fan, Zhang, and Huang]{memoryvla}
Hao Shi, Bin Xie, Yingfei Liu, Lin Sun, Fengrong Liu, Tiancai Wang, Erjin Zhou,
  Haoqiang Fan, Xiangyu Zhang, and Gao Huang.
\newblock {MemoryVLA}: Perceptual-cognitive memory in vision-language-action
  models for robotic manipulation.
\newblock In \emph{International Conference on Learning Representations},
  2026{\natexlab{b}}.

\bibitem[Shukor et~al.(2025)Shukor, Aubakirova, Capuano, Kooijmans, Palma,
  Zouitine, Aractingi, Pascal, Russi, Marafioti, et~al.]{smolvla}
Mustafa Shukor, Dana Aubakirova, Francesco Capuano, Pepijn Kooijmans, Steven
  Palma, Adil Zouitine, Michel Aractingi, Caroline Pascal, Martino Russi,
  Andres Marafioti, et~al.
\newblock {SmolVLA}: A vision-language-action model for affordable and
  efficient robotics, 2025.
\newblock arXiv preprint arXiv:2506.01844.

\bibitem[Song et~al.(2025{\natexlab{a}})Song, Qu, Yao, Chen, Lv, Tang, Shi,
  Ren, Yao, Zhao, et~al.]{hume}
Haoming Song, Delin Qu, Yuanqi Yao, Qizhi Chen, Qi Lv, Yiwen Tang, Modi Shi,
  Guanghui Ren, Maoqing Yao, Bin Zhao, et~al.
\newblock Hume: Introducing system-2 thinking in visual-language-action model,
  2025{\natexlab{a}}.
\newblock arXiv preprint arXiv:2505.21432.

\bibitem[Song et~al.(2021)Song, Meng, and Ermon]{ddim}
Jiaming Song, Chenlin Meng, and Stefano Ermon.
\newblock Denoising diffusion implicit models.
\newblock In \emph{International Conference on Learning Representations}, 2021.

\bibitem[Song et~al.(2025{\natexlab{b}})Song, Chen, Ding, Zhao, Zhao, Zhong,
  Ge, Li, Wang, Wang, et~al.]{pdvla}
Wenxuan Song, Jiayi Chen, Pengxiang Ding, Han Zhao, Wei Zhao, Zhide Zhong,
  Zongyuan Ge, Zhijun Li, Donglin Wang, Lujia Wang, et~al.
\newblock {PD-VLA}: Accelerating vision-language-action model integrated with
  action chunking via parallel decoding.
\newblock In \emph{IEEE/RSJ International Conference on Intelligent Robots and
  Systems}, pages 13162--13169, 2025{\natexlab{b}}.

\bibitem[Song et~al.(2023)Song, Dhariwal, Chen, and
  Sutskever]{consistencymodels}
Yang Song, Prafulla Dhariwal, Mark Chen, and Ilya Sutskever.
\newblock Consistency models.
\newblock In \emph{International Conference on Machine Learning}, 2023.

\bibitem[Sun et~al.(2026{\natexlab{a}})Sun, Du, Feng, Luo, Ding, Shen, Wang,
  He, and Li]{rocket}
Guoheng Sun, Tingting Du, Kaixi Feng, Chenxiang Luo, Xingguo Ding, Zheyu Shen,
  Ziyao Wang, Yexiao He, and Ang Li.
\newblock {ROCKET}: Residual-oriented multi-layer alignment for spatially-aware
  vision-language-action models.
\newblock In \emph{Advances in Neural Information Processing Systems},
  2026{\natexlab{a}}.

\bibitem[Sun et~al.(2026{\natexlab{b}})Sun, Zhang, Qi, Ren, Liu, Zhu, Sun, Jin,
  and Chen]{vlajepa}
Jingwen Sun, Wenyao Zhang, Zekun Qi, Shaojie Ren, Zezhi Liu, Hanxin Zhu,
  Guangzhong Sun, Xin Jin, and Zhibo Chen.
\newblock {VLA-JEPA}: Enhancing vision-language-action model with latent world
  model.
\newblock In \emph{European Conference on Computer Vision}, 2026{\natexlab{b}}.

\bibitem[Tian et~al.(2025)Tian, Yang, Zeng, Wang, Lin, Dong, and Pang]{seer}
Yang Tian, Sizhe Yang, Jia Zeng, Ping Wang, Dahua Lin, Hao Dong, and Jiangmiao
  Pang.
\newblock Predictive inverse dynamics models are scalable learners for robotic
  manipulation.
\newblock In \emph{International Conference on Learning Representations}, 2025.

\bibitem[Wang et~al.(2026)Wang, Li, Wang, Zhang, Li, Chen, Wang, and
  Zhang]{unifiedvla}
Yuqi Wang, Xinghang Li, Wenxuan Wang, Junbo Zhang, Yingyan Li, Yuntao Chen,
  Xinlong Wang, and Zhaoxiang Zhang.
\newblock Unified vision-language-action model.
\newblock In \emph{International Conference on Learning Representations}, 2026.

\bibitem[Wu et~al.(2026)Wu, Fan, Liao, Jiang, Yang, Luo, Wu, Zheng, and
  Loy]{vlanext}
Xiao-Ming Wu, Bin Fan, Kang Liao, Jian-Jian Jiang, Runze Yang, Yihang Luo,
  Zhonghua Wu, Wei-Shi Zheng, and Chen~Change Loy.
\newblock {VLANeXt}: Recipes for building strong {VLA} models.
\newblock In \emph{International Conference on Machine Learning}, 2026.

\bibitem[Xiao et~al.(2026)Xiao, Li, Yang, Zeng, Lin, Chang, Xiong, Xu, Wei, Ma,
  et~al.]{actionmanifold}
Junjin Xiao, Dongyang Li, Yandan Yang, Shuang Zeng, Tong Lin, Xinyuan Chang,
  Feng Xiong, Mu Xu, Xing Wei, Zhiheng Ma, et~al.
\newblock Learning action manifold with multi-view latent priors for robotic
  manipulation, 2026.
\newblock arXiv preprint arXiv:2605.11832.

\bibitem[Xu et~al.(2025)Xu, Wang, Xia, Zhu, Huang, and Xu]{vlacache}
Siyu Xu, Yunke Wang, Chenghao Xia, Dihao Zhu, Tao Huang, and Chang Xu.
\newblock {VLA-Cache}: Efficient vision-language-action manipulation via
  adaptive token caching.
\newblock In \emph{Advances in Neural Information Processing Systems}, 2025.

\bibitem[Yang et~al.(2026{\natexlab{a}})Yang, Di, Tang, Zhang, Fan, Li, Chen,
  Su, and Ma]{chainofworld}
Fuxiang Yang, Donglin Di, Lulu Tang, Xuancheng Zhang, Lei Fan, Hao Li, Wei
  Chen, Tonghua Su, and Baorui Ma.
\newblock Chain of world: World model thinking in latent motion.
\newblock In \emph{Proceedings of the IEEE/CVF Conference on Computer Vision
  and Pattern Recognition}, 2026{\natexlab{a}}.

\bibitem[Yang et~al.(2026{\natexlab{b}})Yang, Ci, Chen, Lv, Cai, and
  Shou]{actionmap}
Pei Yang, Hai Ci, Yanzhe Chen, Qi Lv, Han Cai, and Mike~Zheng Shou.
\newblock {ActionMap}: Robot policy learning via voxel action heatmap,
  2026{\natexlab{b}}.
\newblock arXiv preprint arXiv:2606.06904.

\bibitem[Yang et~al.(2025)Yang, Duan, Xie, Cao, Shen, Song, Zhao, Jin, Sun, Xu,
  et~al.]{fpcvla}
Yifan Yang, Zhixiang Duan, Tianshi Xie, Fuyu Cao, Pinxi Shen, Peili Song,
  Chenyang Zhao, Piaopiao Jin, Guokang Sun, Shaoqing Xu, et~al.
\newblock {FPC-VLA}: A vision-language-action framework with a supervisor for
  failure prediction and correction, 2025.
\newblock arXiv preprint arXiv:2509.04018.

\bibitem[Yang et~al.(2026{\natexlab{c}})Yang, Li, Chen, Song, Wang, Xiao, Su,
  Qiaoben, Liu, and Deng]{mantis}
Yi Yang, Xueqi Li, Yiyang Chen, Jin Song, Yihan Wang, Zipeng Xiao, Jiadi Su,
  You Qiaoben, Pengfei Liu, and Zhijie Deng.
\newblock {Mantis}: A versatile vision-language-action model with disentangled
  visual foresight.
\newblock In \emph{Proceedings of the IEEE/CVF Conference on Computer Vision
  and Pattern Recognition}, 2026{\natexlab{c}}.

\bibitem[Ye et~al.(2026)Ye, Gao, Yang, Zheng, Wang, Chen, Chen, Chen, Liu, and
  Jia]{starvla}
Jinhui Ye, Ning Gao, Senqiao Yang, Jinliang Zheng, Zixuan Wang, Yuxin Chen,
  Pengguang Chen, Yilun Chen, Shu Liu, and Jiaya Jia.
\newblock Less is more: Reducing complexity in vision-language-action systems.
\newblock In \emph{European Conference on Computer Vision}, 2026.

\bibitem[Yin et~al.(2025)Yin, Lin, Xu, Tam, Zeng, Liu, and Yin]{deepthinkvla}
Cheng Yin, Yankai Lin, Wang Xu, Sikyuen Tam, Xiangrui Zeng, Zhiyuan Liu, and
  Zhouping Yin.
\newblock {DeepThinkVLA}: Enhancing reasoning capability of
  vision-language-action models, 2025.
\newblock arXiv preprint arXiv:2511.15669.

\bibitem[Yu et~al.(2026)Yu, You, Wang, Liang, Ping, Tian, Chen, Cai, Gong, Wu,
  et~al.]{affordancevla}
Qize Yu, Jiadi You, Yuran Wang, Jiaqi Liang, Bowen Ping, Yang Tian, Yue Chen,
  Minghong Cai, Zeying Gong, Ruihai Wu, et~al.
\newblock {AffordanceVLA}: A vision-language-action model empowering action
  generation through affordance-aware understanding, 2026.
\newblock arXiv preprint arXiv:2606.06155.

\bibitem[Yuan et~al.(2026)Yuan, Dong, Liu, and Zhao]{fastwam}
Tianyuan Yuan, Zibin Dong, Yicheng Liu, and Hang Zhao.
\newblock {Fast-WAM}: Do world action models need test-time future
  imagination?, 2026.
\newblock arXiv preprint arXiv:2603.16666.

\bibitem[Zhang et~al.(2025{\natexlab{a}})Zhang, Chen, Xu, Huang, Zhou, Yuan,
  Cai, Huang, Quan, Xu, et~al.]{fourdvla}
Jiahui Zhang, Yurui Chen, Yueming Xu, Ze Huang, Yanpeng Zhou, Yu-Jie Yuan,
  Xinyue Cai, Guowei Huang, Xingyue Quan, Hang Xu, et~al.
\newblock {4D-VLA}: Spatiotemporal vision-language-action pretraining with
  cross-scene calibration.
\newblock In \emph{Advances in Neural Information Processing Systems},
  2025{\natexlab{a}}.

\bibitem[Zhang et~al.(2026{\natexlab{a}})Zhang, Hsieh, Wan, Lin, Wang, Wang,
  Lei, and Zhang]{quantvla}
Jingxuan Zhang, Yunta Hsieh, Zhongwei Wan, Haokun Lin, Xin Wang, Ziqi Wang,
  Yingtie Lei, and Mi Zhang.
\newblock {QuantVLA}: Scale-calibrated post-training quantization for
  vision-language-action models.
\newblock In \emph{Proceedings of the IEEE/CVF Conference on Computer Vision
  and Pattern Recognition}, 2026{\natexlab{a}}.

\bibitem[Zhang et~al.(2026{\natexlab{b}})Zhang, Zhang, Xu, Sun, Xue, Wen, Guo,
  Guo, Liufu, Liu, et~al.]{a1}
Kaidong Zhang, Jian Zhang, Rongtao Xu, Yu Sun, Shuoshuo Xue, Youpeng Wen,
  Xiaoyu Guo, Minghao Guo, Weijia Liufu, Zihou Liu, et~al.
\newblock {A1}: A fully transparent open-source, adaptive and efficient
  truncated vision-language-action model, 2026{\natexlab{b}}.
\newblock arXiv preprint arXiv:2604.05672.

\bibitem[Zhang et~al.(2025{\natexlab{b}})Zhang, Liu, Qi, Wang, Yu, Zhang, Dong,
  He, Wang, Zhang, et~al.]{dreamvla}
Wenyao Zhang, Hongsi Liu, Zekun Qi, Yunnan Wang, Xinqiang Yu, Jiazhao Zhang,
  Runpei Dong, Jiawei He, He Wang, Zhizheng Zhang, et~al.
\newblock {DreamVLA}: A vision-language-action model dreamed with comprehensive
  world knowledge.
\newblock In \emph{Advances in Neural Information Processing Systems},
  2025{\natexlab{b}}.

\bibitem[Zhang et~al.(2026{\natexlab{c}})Zhang, Jiang, Cheng, Li, Liu, Zhao,
  Luo, Zhou, and Yu]{gaussiandream}
Zijian Zhang, Yuqing Jiang, Qian Cheng, Xiaofan Li, Si Liu, Ding Zhao, Ping
  Luo, Weitao Zhou, and Haibao Yu.
\newblock {GaussianDream}: A feed-forward {3D} {Gaussian} world model for
  robotic manipulation, 2026{\natexlab{c}}.
\newblock arXiv preprint arXiv:2605.20752.

\bibitem[Zhao et~al.(2025)Zhao, Lu, Kim, Fu, Zhang, Wu, Li, Ma, Han, Finn,
  et~al.]{cotvla}
Qingqing Zhao, Yao Lu, Moo~Jin Kim, Zipeng Fu, Zhuoyang Zhang, Yecheng Wu,
  Zhaoshuo Li, Qianli Ma, Song Han, Chelsea Finn, et~al.
\newblock {CoT-VLA}: Visual chain-of-thought reasoning for
  vision-language-action models.
\newblock In \emph{Proceedings of the IEEE/CVF Conference on Computer Vision
  and Pattern Recognition}, pages 1702--1713, 2025.

\bibitem[Zhao et~al.(2023)Zhao, Kumar, Levine, and Finn]{act}
Tony~Z. Zhao, Vikash Kumar, Sergey Levine, and Chelsea Finn.
\newblock Learning fine-grained bimanual manipulation with low-cost hardware.
\newblock In \emph{Robotics: Science and Systems}, 2023.

\bibitem[Zheng et~al.(2025{\natexlab{a}})Zheng, Li, Liu, Zheng, Wang, Ou, Liu,
  Liu, Zhang, and Zhan]{uniact}
Jinliang Zheng, Jianxiong Li, Dongxiu Liu, Yinan Zheng, Zhihao Wang, Zhonghong
  Ou, Yu Liu, Jingjing Liu, Ya-Qin Zhang, and Xianyuan Zhan.
\newblock Universal actions for enhanced embodied foundation models.
\newblock In \emph{Proceedings of the IEEE/CVF Conference on Computer Vision
  and Pattern Recognition}, pages 22508--22519, 2025{\natexlab{a}}.

\bibitem[Zheng et~al.(2026)Zheng, Li, Wang, Liu, Kang, Feng, Zheng, Zou, Chen,
  Zeng, et~al.]{xvla}
Jinliang Zheng, Jianxiong Li, Zhihao Wang, Dongxiu Liu, Xirui Kang, Yuchun
  Feng, Yinan Zheng, Jiayin Zou, Yilun Chen, Jia Zeng, et~al.
\newblock {X-VLA}: Soft-prompted transformer as scalable cross-embodiment
  vision-language-action model.
\newblock In \emph{International Conference on Learning Representations}, 2026.

\bibitem[Zheng et~al.(2025{\natexlab{b}})Zheng, Liang, Huang, Gao,
  Daum{\'e}~III, Kolobov, Huang, and Yang]{tracevla}
Ruijie Zheng, Yongyuan Liang, Shuaiyi Huang, Jianfeng Gao, Hal Daum{\'e}~III,
  Andrey Kolobov, Furong Huang, and Jianwei Yang.
\newblock {TraceVLA}: Visual trace prompting enhances spatial-temporal
  awareness for generalist robotic policies.
\newblock In \emph{International Conference on Learning Representations},
  2025{\natexlab{b}}.

\bibitem[Zhong et~al.(2026)Zhong, Liu, Wei, Xiong, Liu, and Ren]{acotvla}
Linqing Zhong, Yi Liu, Yifei Wei, Ziyu Xiong, Si Liu, and Guanghui Ren.
\newblock {ACoT-VLA}: Action chain-of-thought for vision-language-action
  models.
\newblock In \emph{Proceedings of the IEEE/CVF Conference on Computer Vision
  and Pattern Recognition}, 2026.

\bibitem[Zhong et~al.(2025)Zhong, Yan, Li, Liu, Gong, Zhang, Song, Chen, Zheng,
  Wang, et~al.]{flowvla}
Zhide Zhong, Haodong Yan, Junfeng Li, Xiangchen Liu, Xin Gong, Tianran Zhang,
  Wenxuan Song, Jiayi Chen, Xinhu Zheng, Hesheng Wang, et~al.
\newblock {FlowVLA}: Visual chain of thought-based motion reasoning for
  vision-language-action models, 2025.
\newblock arXiv preprint arXiv:2508.18269.

\bibitem[Zhou et~al.(2024)Zhou, Du, Chen, Li, Yeung, and Gan]{robodreamer}
Siyuan Zhou, Yilun Du, Jiaben Chen, Yandong Li, Dit-Yan Yeung, and Chuang Gan.
\newblock {RoboDreamer}: Learning compositional world models for robot
  imagination.
\newblock In \emph{International Conference on Machine Learning}, 2024.

\end{thebibliography}
}
\end{document}